\documentclass[10pt,twocolumn,letterpaper]{article}
\pdfoutput=1
\usepackage[pagenumbers]{cvpr}

\usepackage{xcolor}
\usepackage{makecell}
\usepackage{multirow}
\usepackage{pifont}
\usepackage{colortbl}
\definecolor{aliceblue}{rgb}{0.94, 0.97, 1.0}
\usepackage{amsmath,amsfonts,bm}

\def\eqref#1{equation~\ref{#1}}

\def\1{\bm{1}}

\def\va{{\bm{a}}}
\def\vb{{\bm{b}}}

\def\vh{{\bm{h}}}

\def\vo{{\bm{o}}}

\def\mW{{\bm{W}}}

\DeclareMathAlphabet{\mathsfit}{\encodingdefault}{\sfdefault}{m}{sl}
\SetMathAlphabet{\mathsfit}{bold}{\encodingdefault}{\sfdefault}{bx}{n}

\def\gD{{\mathcal{D}}}

\def\gL{{\mathcal{L}}}

\newcommand{\E}{\mathbb{E}}

\usepackage{trimclip}
\colorlet{PaperShade}{gray!15}
\newcommand{\shadedrow}{\PaperShadedRow}
\newcommand{\PaperShadedRow}{\rowcolor{PaperShade}}
\AtBeginEnvironment{tabular*}{%
  \renewcommand{\PaperShadedRow}{\rowcolor{PaperShade}[\tabcolsep][\textwidth]}}
\newsavebox{\PaperClipBox}
\newenvironment{PaperClipWidth}
  {\begin{lrbox}{\PaperClipBox}}
  {\end{lrbox}\clipbox{0pt 0pt 0pt 0pt}{\usebox{\PaperClipBox}}}
\BeforeBeginEnvironment{tabular*}{\begin{PaperClipWidth}}
\AfterEndEnvironment{tabular*}{\end{PaperClipWidth}}
\newcommand{\PaperTableStyle}{%
  \setlength{\aboverulesep}{1.5pt}%
  \setlength{\belowrulesep}{2pt}%
  \renewcommand{\arraystretch}{1.05}}
\makeatletter
\newcommand{\tabheadrule}{\noalign{\ifnum0=`}\fi
  \@aboverulesep=\aboverulesep \global\@belowrulesep=\belowrulesep
  \global\@thisruleclass=\@ne
  \@ifnextchar[{\@BTrule}{\@BTrule[1.2pt]}}
\makeatother
\newcommand{\tablehead}[2][c]{%
  \begingroup\renewcommand{\arraystretch}{1}%
  \begin{tabular}[c]{@{\extracolsep{0pt}}#1@{}}#2\end{tabular}%
  \endgroup}
\definecolor{tabgain}{rgb}{0.05,0.42,0.05}
\definecolor{tabdrop}{RGB}{160,0,0}
\newcommand{\deltasize}{\fontsize{6}{7}\selectfont}
\newlength{\scorewidth}
\newlength{\deltawidth}
\def\deltaabs#1#2\relax{#2}
\newcommand{\printdelta}[1]{(%
  \ifdim #1pt>0pt\makebox[0.6em][c]{+}\makebox[1.3em][r]{\deltaabs#1\relax}%
  \else\ifdim #1pt<0pt\makebox[0.6em][c]{\textminus}\makebox[1.3em][r]{\deltaabs#1\relax}%
  \else\makebox[0.6em][c]{\ensuremath{\pm}}\makebox[1.3em][r]{0.0}\fi\fi)}
\newcommand{\scorepair}[2]{\begingroup
  \settowidth{\scorewidth}{{\bfseries 00.0}}%
  \settowidth{\deltawidth}{{\normalfont\deltasize\printdelta{+0.0}}}%
  \mbox{\makebox[\scorewidth][r]{#1}\,%
    {\normalfont\deltasize\makebox[\deltawidth][l]{#2}}}%
  \endgroup}
\newcommand{\scoreonly}[1]{\scorepair{#1}{}}
\newcommand{\scoredelta}[2]{\scorepair{#1}{%
  \ifdim #2pt>0pt\textcolor{tabgain}{\printdelta{#2}}%
  \else\ifdim #2pt<0pt\textcolor{tabdrop}{\printdelta{#2}}%
  \else\printdelta{#2}\fi\fi}}

\definecolor{cvprblue}{rgb}{0.21,0.49,0.74}
\usepackage[pagebackref,breaklinks,colorlinks,allcolors=cvprblue]{hyperref}

\def\confName{CVPR}
\def\confYear{2027}

\title{ActAlign: Action-Aware Representation Alignment for Generalizable Vision-Language-Action Models}

\author{
Yiyuan Yang\textsuperscript{1} \quad
Guodong Long\textsuperscript{1} \quad
Xiangpeng Yang\textsuperscript{1} \quad
Dikai Liu\textsuperscript{1} \quad
Qinghua Lu\textsuperscript{2} \quad
Jing Jiang\textsuperscript{1}\\[2pt]
\textsuperscript{1}University of Technology Sydney \qquad
\textsuperscript{2}CSIRO\\[4pt]
{\small Code: \url{https://github.com/Lydia-yang/ActAlign}}
}

\begin{document}
\maketitle
\begin{abstract}
Inspired by the success of vision-language models (VLMs), vision-language-action models (VLAs) have been proposed to extend pretrained VLMs to embodied decision-making with action prediction heads by training on robot data. However, generalization remains a key challenge for VLAs, particularly under out-of-domain distribution shifts. Existing methods mainly exploit the inherited visual-language understanding ability of VLMs for object- or semantic-level generalization, but often struggle with action-related generalization, such as variations in robot initial states and camera views. We attribute this limitation to the representation gap between VLM pretraining and VLA requirements: VLMs learn object- and semantic-centric representations, while VLA tasks require action-aware representations that capture discriminative action-related information.
To bridge this gap, we propose ActAlign, a method for learning action-aware representations without additional annotations. First, ActAlign leverages action embeddings as dense supervision to explicitly align VLM representations with action-aware structures through a decoder-based reconstruction objective. Second, it shares the action decoder between the alignment module and the diffusion action head, combining representation alignment and action generation within a unified action-aware latent space for better generation. Extensive experiments on simulation and real-robot benchmarks show that ActAlign improves VLA performance and generalization.
\end{abstract}

\section{Introduction}
\label{sec:intro}

Vision-language models (VLMs) \cite{yang2025qwen3} have achieved significant progress in aligning visual perception with natural language understanding to recognize, describe, and reason about complex visual environments. Inspired by this success, vision-language-action models (VLAs) \cite{black2024pi_0,bjorck2025gr00t,kim2024openvla} extend VLMs to embodied control by predicting executable actions from visual observations and language instructions.

\begin{figure}[t]
\centering
\includegraphics[width=0.98\columnwidth]{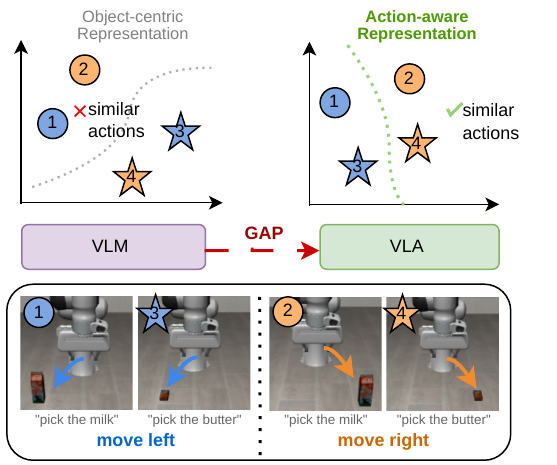}
\caption{Illustration of the representation gap between VLMs and VLAs. Colors denote actions and shapes denote objects. VLMs learn object-centric representations that group similar objects together but mix different actions (left), whereas VLA tasks require action-aware representations that learn similar actions (right).}
\label{fig1-intro}
\end{figure}

Despite their effectiveness in in-distribution settings, current VLA methods still struggle with generalization \cite{hung2025nora}, especially under out-of-domain distribution (OOD) shifts. Existing studies \cite{cen2025worldvla,hancock2025actions,lian2026langforce} mainly address this issue by preserving the inherited capabilities of pretrained VLMs for object- or scene-level generalization. However, they largely overlook action-related generalization, such as variations in robot initial states and camera views, which require understanding the robot state and manipulation dynamics beyond object-level semantic understanding. Consequently, current VLAs exhibit weaker performance under action-related distribution shifts \cite{fei2025libero}, making robust action-related generalization a central challenge for current models.

We approach this challenge from the perspective of the representation gap between VLM pretraining and VLA task requirements. VLMs are primarily optimized to encode object- and semantic-level information in representations, such as recognizing visual concepts, describing scenes, and aligning images with language. However, their representations do not explicitly encode the action-aware information required for VLA tasks.
For example, as illustrated in Fig.~\ref{fig1-intro}, moving left and moving right to ``pick the milk'' involve the same object and instruction, and thus share similar semantic representations, but require different actions, whereas ``pick the milk'' and ``pick the butter'' involve different objects yet can require the same action.
Semantic similarity therefore does not imply action similarity. This raises a key question: \emph{how can pretrained VLM representations be enriched with action-aware information to further improve generalization?}

\begin{figure}[t]
\centering
\includegraphics[width=0.98\columnwidth]{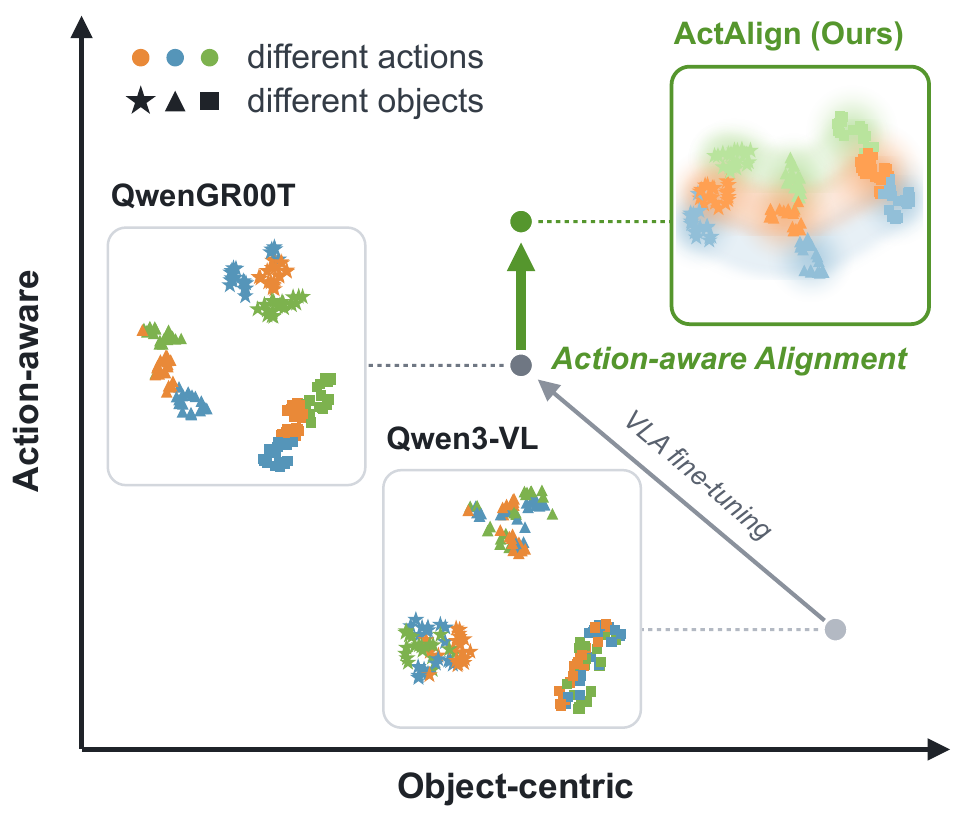}
\caption{Object–action representation comparison of models. VLA fine-tuning (QwenGR00T) introduces partial action awareness, while ActAlign further enriches the VLM representations with action-aware information via explicit alignment.}
\label{fig1-intro-tsne}
\end{figure}

Although standard VLA fine-tuning can implicitly capture action-relevant information to some extent, the limited action-related generalization of current VLAs motivates more explicit supervision for learning action-aware representations. To this end, we propose ActAlign, which learns action-aware representations explicitly without relying on extra data resources or annotations (see Fig. \ref{fig1-intro-tsne}).

Our method comprises two designs: action-aware representation alignment through action reconstruction and action decoder sharing to combine alignment with action generation.
First, we use continuous action embeddings through trajectory reconstruction to explicitly guide action-aware alignment of VLM representations.
These embeddings are designed to capture continuous action patterns and fine-grained variations that coarse annotated language descriptions may overlook.
Second, we share the action decoder between the representation-alignment module and the diffusion action prediction head. Jointly optimizing both branches through this shared decoder combines action-aware representation learning with action generation, encouraging the two processes to operate in a common action-aware latent space for better generation.

Extensive experiments on LIBERO, LIBERO-Plus, SimplerEnv, RoboTwin, and real-robot tasks demonstrate the effectiveness and generalization capabilities of our method.
Our main contributions are summarized as follows:

\begin{itemize}
    \item We investigate action-related generalization from a representation-learning perspective, highlighting the gap between VLM's semantic representation and the action-aware information required for VLA tasks.
    \item We propose ActAlign, a method that explicitly learns action-aware representations without additional annotations, by aligning representations with action embeddings via reconstruction and sharing the action decoder to combine representation alignment with action generation.
    \item Our proposed method achieves strong performance across multiple simulation and real-robot benchmarks, with particularly notable improvements in generalization and robustness under diverse out-of-distribution settings.

\end{itemize}

\section{Related Work}
\label{sec:RW}
\paragraph{Vision-Language-Action (VLA) Models.}
With the rapid progress of vision-language models \cite{yang2025qwen3}, recent works have increasingly adapted VLMs into VLAs for robotic control. These methods \cite{team2024octo,o2024open,wen2025diffusionvla,liu2025hybridvla,black2024pi_0,intelligence2025pi_,bjorck2025gr00t,kim2024openvla,kim2025fine,brohan2022rt,zitkovich2023rt,wang2026vla,chi2025diffusion,liang2025discrete,zhong2026noise,kim2025contrastive,dalal2026generalizable} typically build upon pretrained VLMs for visual-language understanding and reasoning, and attach an additional action head to generate executable actions in an end-to-end manner.
To further enhance VLM representations for VLA tasks, recent works have explored various adaptation strategies, including improving reasoning and planning abilities \cite{cen2025worldvla,zhao2025cot,huang2026fast,bai2026latent,huang2026thinkact}, and strengthening visual understanding \cite{zheng2024tracevla,qu2025spatialvla,song2026reconvla,fan2025interleave,liu2026ttf,li2026semanticvla}. However, these approaches typically rely on task-specific auxiliary supervision and extra training data, which may introduce additional biases and limit their general applicability \cite{zhang2026vlm4vla,lian2026langforce}. In contrast, our method investigates the gap between VLMs and VLAs from the perspective of action-aware representation and provides a solution without extra data or annotations.

\begin{figure*}[t]
\centering
\includegraphics[width=0.99\textwidth]{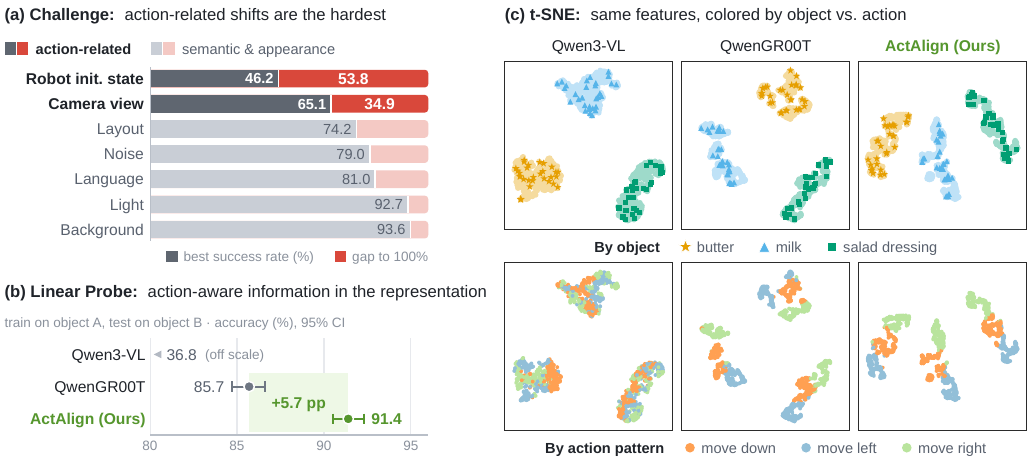}
\caption{\textbf{(a)} Best success rate under each shift evaluated in the original LIBERO-Plus study~\cite{fei2025libero}. Action-related shifts (robot initial state and camera view) are the hardest. \textbf{(b)} Probing action-aware information in the representations: a linear probe predicts the action pattern from frozen features, with the head trained on one object and tested on another. Qwen3-VL features carry little action-aware information, QwenGR00T acquires some through VLA fine-tuning, and ActAlign encodes the most. \textbf{(c)} t-SNE of the same features, colored by object (top) and by action pattern (bottom). All three models separate objects. Qwen3-VL mixes action patterns, QwenGR00T forms small action sub-clusters within each object group, while ActAlign learns action-aware representations, separating action patterns most clearly.
}
\label{fig1-gtype}
\end{figure*}

\paragraph{Generalization in VLA.}
Generalization under out-of-domain shifts is essential for VLAs to operate across diverse environments.
Existing works in VLAs \cite{zhang2024grape,kim2024openvla,cen2025worldvla,hancock2025actions,lian2026langforce} mainly focus on object-level or semantic generalization by preserving and leveraging the visual-language understanding ability of pretrained VLMs, such as generalization to novel objects, background changes, and instruction variations. While effective, these methods still struggle with action-related generalization, such as changes in initial robot states and camera views, which require capturing robot states and manipulation dynamics beyond object semantics \cite{fei2025libero}. Our method fills this gap by introducing an action-aware representation learning framework that explicitly aligns VLM representations with action-aware structures, thereby improving robustness and generalization.

\section{Motivation}
\label{sec-motivation}
Current methods \cite{kim2024openvla,cen2025worldvla,hancock2025actions} mainly rely on the representations inherited from pretrained VLMs to support visual-language understanding and action prediction. Although effective for object- and semantic-level generalization, these methods still struggle with action-related distribution shifts. As shown in Fig.~\ref{fig1-gtype}(a), robot initial state and camera view generalization consistently achieve lower scores than language- and background-level semantic generalization, indicating that these action-relevant settings remain more challenging for current VLA models.
In this section, we further analyze this problem and highlight the importance of learning action-aware representations.

\paragraph{Gap Between VLM and VLA.}
VLMs mainly focus on object-centric understanding, as they are optimized for recognizing visual concepts and describing scenes. However, VLA models should understand both what to manipulate and how to act, requiring representations that capture action-relevant factors, such as robot states and manipulation dynamics.
For instance, as shown in Figure~\ref{fig1-intro}, moving left to ``pick the milk'' and ``pick the butter'' require similar action patterns even when applied to different objects, while the same object may require different actions under different settings.
Therefore, directly relying on VLM representations may lead the model to focus excessively on object semantics while overlooking the action structure.

\paragraph{Experiments Analysis.}
To further investigate this issue, we conduct two empirical analyses: linear probing, which quantifies how much action-aware information the representations contain, and t-SNE visualization, which shows how they are organized. Both analyses are conducted on the LIBERO-Plus~\cite{fei2025libero} and compare Qwen3-VL~\cite{yang2025qwen3} with QwenGR00T~\cite{community2026starvla}, which implements GR00T with Qwen3-VL as the backbone and fine-tunes it on robot data.

For probing, we train a linear action-pattern classifier on frozen representations with only the image and instruction as input. To test whether the encoded action information is shared across objects, the head is trained on samples of one object and evaluated on samples of a different object. We evaluate three object pairs, with 40 runs per pair under varying states (e.g., varied initial positions and environment conditions), and report the mean accuracy with confidence interval over all runs. As shown in Fig.~\ref{fig1-gtype}(b), Qwen3-VL achieves 36.8\% accuracy, close to the random level, indicating limited action-aware information in VLM representations. QwenGR00T reaches 85.7\%, showing that VLA fine-tuning enhances such information, while ActAlign further improves accuracy to 91.4\%, suggesting that implicitly learning action-relevant information through the action-prediction objective alone is insufficient and motivating explicit enhancement of action-aware representations.

\begin{figure*}[t]
\centering
\includegraphics[width=0.97\textwidth]{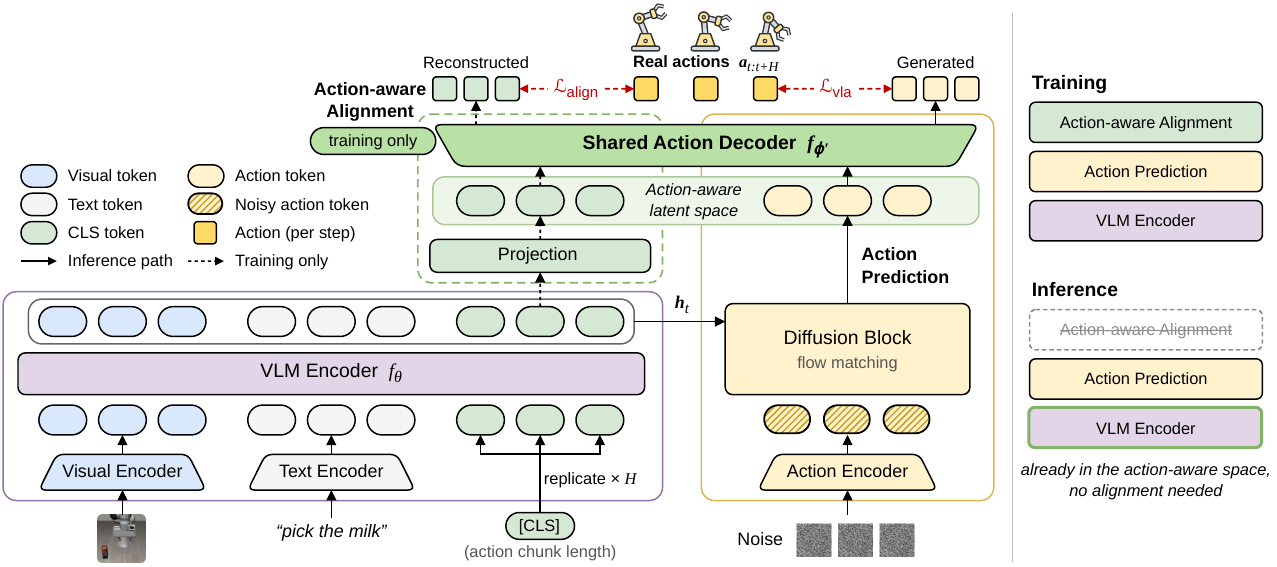}
\caption{Overall framework of ActAlign. The model consists of a VLM encoder, an action-aware alignment module, and an action prediction module. During training, after obtaining representations via the VLM encoder, the alignment module uses action embeddings as dense supervision to learn action-aware representations via reconstruction loss $\gL_{align}$, and the action prediction module generates continuous action trajectories via diffusion loss $\gL_{vla}$ with a shared decoder to operate in the same action-aware latent space. During inference, only the VLM encoder and action prediction module are used for action generation.}
\label{fig1-framework}
\end{figure*}

The t-SNE visualization in Fig.~\ref{fig1-gtype}(c) is consistent with these numbers. The representations of Qwen3-VL cluster mainly by object category, while action patterns are mixed, suggesting that the inherited VLM features are dominated by object-centric information. QwenGR00T exhibits small action sub-clusters within each object cluster, but samples with the same action pattern from different objects are not close. Together, these results suggest that existing VLA adaptation only partially captures action-aware structure, which is consistent with its weaker performance under robot initial-state and camera-view shifts in Fig.~\ref{fig1-gtype}(a) and motivates enhancing action-aware representations explicitly.

\section{Method}
\label{sec:method}
As shown in Fig.~\ref{fig1-framework}, the overall framework of our proposed ActAlign consists of two main components: a diffusion-based action prediction module that generates executable continuous action trajectories, and an action-aware representation alignment module that enforces the VLM representations toward an action-aware latent space. We introduce the details of each component in the following.

\subsection{Action Prediction}
To adapt VLMs to VLAs for action prediction, we follow previous works \cite{intelligence2025pi_,bjorck2025gr00t} by introducing a diffusion-based action head on top of the VLM backbone for more efficient and continuous action generation. Given the image observation $\vo_t$ and a language instruction $l$ at $t$ time step, the VLM $f_\theta$ first encodes the visual and textual inputs through attention layers to obtain a task-conditioned representation $\vh_t=f_\theta(\vo_t,l)$. The diffusion action head $f_\phi$ then takes $\vh_t$ as the condition and learns to generate a continuous action trajectory over a horizon of $H$ steps $\{\va_t,...,\va_{t+H-1}\}$.
Specifically, we adapt the flow-matching \cite{lipman2022flow} process during training, where Gaussian noise $\epsilon$ is added to the ground-truth action sequence at a randomly sampled diffusion step $k$, obtaining the noisy action $\va_{t:t+H-1}^{k,\epsilon}=k*\va_{t:t+H-1}+(1-k)\epsilon$. The action head is trained to predict the flow vector field $\va_{t:t+H-1}-\epsilon$, which can be formulated as:
\begin{equation}
\label{eq-vla}
\gL_{vla} = \E_{\gD,k,\epsilon}[||\va_{t:t+H-1}-\epsilon-f_\phi(a_{t:t+H-1}^{k,\epsilon},\vh_t)||^2],
\end{equation}
where $\gD$ denotes the dataset and $\hat{y}_{t:t+H-1}=f_\phi(a_{t:t+H-1}^{k,\epsilon},\vh_t)$ denotes the output from the diffusion action head conditioned on the representation $\vh_t$.

\subsection{Action-aware Representation Alignment}
As analyzed in Motivation, learning action-aware representations explicitly is essential for improving VLA generalization. One straightforward approach is to construct action-understanding tasks with annotated language supervision, such as visual question answering (VQA) \cite{chen2025robo2vlm}.
However, this requires additional data and annotations, making it costly and difficult to scale. In addition, language-based action descriptions are often sparse and limited, as finite words cannot fully describe continuous and fine-grained robot manipulations. To address this, we propose to use action embeddings as dense action descriptions for supervised learning. Since action trajectories are naturally available in VLA training data, they can provide rich supervision for aligning visual-language representations with action-aware structures, without introducing extra data or annotations.

Although action embeddings can provide dense supervision for action-aware representation learning, obtaining such embeddings is non-trivial. Unlike the image domain~\cite{oquab2023dinov2}, the action domain does not have a widely adopted large-scale pretrained encoder for extracting general action representations. To solve this, we learn action embeddings with a decoder-based objective. Specifically, we introduce an action decoder to reconstruct the ground-truth actions from the learnable representations. This forces the representations to encode sufficient information about the underlying action structures.
Additionally, inspired by previous works \cite{yao2025reconstruction} showing that aligning diffusion features with discriminative features benefits generation, we share the action decoder between the alignment module and the diffusion action head. With this design, the alignment module and the action head are combined through the same action-aware decoding space, facilitating the transfer of action-discriminative information to the diffusion action head for improved action generation.

More specifically, we repeat the CLS tokens to match the action chunk length. After feeding them into the VLM, we obtain the hidden states $\vh_t$ and extract the CLS tokens' representations $\vh^{{cls}}_t$, which aggregate information from both visual and textual tokens to capture the task-conditioned context. We then project $\vh^{{cls}}_t$ into the action-aware latent space using a linear layer parameterized by $\mW$ and $\vb$, and feed the projected representation into the shared action decoder from the diffusion action head to reconstruct the corresponding ground-truth action trajectory.
In this way, the VLM representation is explicitly aligned with an action-aware latent space for action-aware representation learning, and the alignment loss is formulated as:
\begin{equation}
\label{eq-align}
\gL_{{align}} =\E_{\gD}[||f_{\phi'}(\mW\vh_t^{cls}+\vb)-\va_{t:t+H-1}||^2],
\end{equation}
where $\gD$ denotes the dataset and $f_{\phi'}$ denotes the shared action decoder.

\paragraph{Overall Objective.}
ActAlign is designed to improve continuous action prediction by enhancing action-aware representation learning for better generalization, and the overall training objective is formulated as:

\begin{equation}
\label{eq-loss}
\gL =\gL_{vla}+\lambda \gL_{{align}},
\end{equation}
where $\gL_{{vla}}$ denotes the diffusion-based action prediction loss in Equation (\ref{eq-vla}), $\gL_{{align}}$ denotes the action-aware representation alignment loss in Equation (\ref{eq-align}), and $\lambda$ is a weighting coefficient that balances the two objectives.

\paragraph{Training and Inference.} We train the whole model end-to-end with the loss in Eq.~(\ref{eq-loss}). Unlike previous works~\cite{bjorck2025gr00t,kim2024openvla} that rely on large-scale pretraining on robot and general vision-language data,  we directly fine-tune the pretrained VLM on the robot data of each benchmark, which is more data-efficient. Meanwhile, ActAlign is not tied to a specific backbone and can be applied in the same way to VLMs that have already been pretrained on robot data, such as VLAct~\cite{yang2026beyond}, for further enhancement. At inference, ActAlign follows the standard VLA pipeline: the VLM encodes the observation and instruction, and the diffusion action head generates the action sequence by iterative denoising conditioned on the VLM representations. The alignment module is used only during training and discarded at test time (see Fig.~\ref{fig1-framework} right), so ActAlign introduces almost no additional inference cost or architectural overhead.

\section{Experiment}
\label{sec:exp}
\definecolor{mygray}{gray}{0.95}
\begin{table*}[h]
    \centering
    \begin{tabular}{l|ccccccc|c}
        \toprule[1.25pt]
        {Methods} & Camera & Robot & Language & Light & Background & Noise & Layout & Average

\\ \hline
\rowcolor{mygray}\multicolumn{9}{l}{ \emph{Trained on LIBERO-Plus (In-domain Adaptation)}} \\
OpenVLA-OFT~\cite{kim2025fine}  & 92.8 & 30.3 & 85.8 & 94.9 & 93.9 & 89.3 & 77.6 & 79.6 \\
\hline
 \rowcolor{mygray}\multicolumn{9}{l}{ \emph{Trained on LIBERO (Generalization)}} \\
OpenVLA~\cite{kim2024openvla} & 0.8 & 3.5 & 23.0 & 8.1 & 34.8 & 15.2 & 28.5 & 15.6 \\
OpenVLA-OFT~\cite{kim2025fine} & \underline{\underline{56.4}} & 31.9 & 79.5 & 88.7 & \underline{\underline{93.3}} & 75.8 & \underline{\underline{74.2}} & \underline{\underline{69.6}} \\
OpenVLA-OFT\_w~\cite{kim2025fine} & 10.4 & 38.7 & 70.5 & 76.8 & \underline{93.6} & 49.9 & 69.9 & 55.8 \\
NORA~\cite{hung2025nora}  & 2.2 & 37.0 & 65.1 & 45.7 & 58.6 & 12.8 & 62.1 & 39.0 \\
WorldVLA~\cite{cen2025worldvla} & 0.1 & 27.9 & 41.6 & 43.7 & 17.1 & 10.9 & 38.0 & 25.0 \\
UniVLA~\cite{bu2025univla}  & 1.8 & \underline{\underline{46.2}} & 69.6 & 69.0 & 81.0 & 21.2 & 31.9 & 42.9 \\
$\pi_0$~\cite{black2024pi_0}  & 13.8 & 6.0 & 58.8 & 85.0 & 81.4 & \underline{79.0} & 68.9 & 53.6 \\
$\pi_0$-Fast~\cite{pertsch2025fast}  & \textbf{65.1} & 21.6 & 61.0 & 73.2 & 73.2 & 74.4 & 68.8 & 61.6 \\
RIPT-VLA~\cite{tan2025interactive}  & 55.2 & 31.2 & 77.6 & 88.4 & 91.6 & 73.5 & \underline{\underline{74.2}} & 68.4 \\
OpenVLA-OFT\_m~\cite{kim2025fine} & 55.6 & 21.7 & \underline{\underline{81.0}} & \underline{\underline{92.7}} & 91.0 & \underline{\underline{78.6}} & 68.7 & 67.9 \\
\hline
QwenGR00T~\cite{community2026starvla}  & 53.1 & \underline{55.5} & \underline{90.6} & \underline{93.1} & \textbf{94.6} & 68.2 & \underline{75.5} & \underline{74.1}\\
\rowcolor{aliceblue!60} ActAlign (Ours) &\underline{59.0}  &\textbf{60.2}  &\textbf{91.2}  &\textbf{96.2} &\underline{\underline{93.3}} &\textbf{79.1} &\textbf{79.7} &\textbf{78.4} \\
        \bottomrule[1.25pt]
    \end{tabular}
    \caption{Simulation results on LIBERO-Plus (out-of-domain performance). The \textbf{best},
\underline{second-best}, and \underline{\underline{third-best}} results are highlighted. Our method achieves the best performance on most of the tasks.}
    \label{table-libero-plus}
\end{table*}

\subsection{Experimental Setup}
\paragraph{Benchmarks.} We evaluate our method on both simulation and real-robot benchmarks. For simulation experiments, we use LIBERO \cite{liu2023libero}, LIBERO-Plus \cite{fei2025libero}, SimplerEnv \cite{li2024evaluating}, and RoboTwin 2.0 \cite{chen2025robotwin} to assess in-domain adaptation, OOD generalization, cross-embodiment performance, and dual-arm manipulation, and report the success rate as a metric. For real-robot experiments, we conduct pick-and-place tasks on a 6-DoF UR arm with a parallel gripper to evaluate in-domain performance and object, robot initial state, and camera view generalization, and report the number of successful trials per task.
\paragraph{Baselines and Implementation.} We compare ActAlign with a broad range of baselines: 1) large pretrained models that learn generalist policies from large-scale robot data, e.g., OpenVLA~\cite{kim2024openvla}, GR00T~\cite{bjorck2025gr00t}, $\pi_0$~\cite{black2024pi_0} and X-VLA~\cite{zheng2026x}; 2) efficient adaptation models with lightweight architectures or fine-tuning schemes, e.g., SmolVLA~\cite{shukor2025smolvla}, VLA-Adapter~\cite{wang2026vla} and QwenGR00T~\cite{community2026starvla}; 3) reasoning/planning-enhanced models that generate intermediate reasoning or plans before predicting actions, e.g., CoT-VLA~\cite{zhao2025cot} and ThinkAct~\cite{huang2026thinkact}; 4) visual-understanding-enhanced models that strengthen spatial or temporal perception, e.g., TraceVLA~\cite{zheng2024tracevla} and SpatialVLA~\cite{qu2025spatialvla}; 5) world-knowledge-enhanced models that incorporate world modeling or future prediction, e.g., WorldVLA~\cite{cen2025worldvla} and InternVLA-A1~\cite{cai2026internvla}; and 6) reinforcement learning-based models, e.g., RIPT-VLA~\cite{tan2025interactive} and VLA-RL~\cite{lu2025vla}. The complete list of compared methods on each benchmark is given in Tables~\ref{table-libero-plus}--\ref{table-real}.
We use Qwen3-VL-4B-Instruct \cite{yang2025qwen3} as the VLM backbone with a diffusion action head and a two-layer MLP action decoder. We set $\lambda=0.1$ and train all learnable components under the end-to-end objective.

\subsection{Main Results}
\paragraph {Results on LIBERO and LIBERO-Plus.} We train ActAlign from scratch on the four LIBERO task suites jointly, and evaluate it on LIBERO for in-domain adaptation and LIBERO-Plus for out-of-domain generalization. As shown in Table~\ref{table-libero-plus}, ActAlign achieves the best average performance on out-of-domain tasks compared with existing baselines, demonstrating the effectiveness of the proposed action-aware representation learning. Notably, our method obtains the highest performance under robot initial-state generalization, with a relative 8.5\% improvement over the baseline, indicating that explicitly enhancing action-aware representations can better handle action-related distribution shifts. This result supports our motivation that robust VLA generalization requires going beyond semantic understanding and capturing the underlying action structure. For in-domain tasks, as shown in Table~\ref{table-libero}, ActAlign achieves comparable average performance to methods that rely on large-scale pretraining data, while obtaining the best results on the Object, Goal, and Long task suites. These results further demonstrate the effectiveness of ActAlign without requiring costly large-scale robot pretraining, highlighting its data efficiency and general applicability.

\begin{table}[h]
    \centering
    \begin{tabular}{l|cccc|c}
        \toprule[1.25pt]
        {Methods}  & PC & MN & OD & OTD & Avg

\\ \hline

 RT-1~\cite{brohan2022rt} & \underline{\underline{89.8}} & 50.0 & 32.3 & 2.6 & 43.7 \\
RT-1-X~\cite{o2024open} & 49.0 & 32.3 & 29.4 & 10.1 & 30.2 \\
RT-2-X~\cite{zitkovich2023rt} & 82.3 & \underline{\underline{79.2}} & 35.3 & 20.6 & 54.4 \\
OpenVLA~\cite{kim2024openvla} & 60.8 & 67.7 & 28.8 & 0.0 & 39.3 \\
CogACT~\cite{li2024cogact} & 89.6 & \underline{80.8} & 28.3 & \textbf{46.6} & \underline{61.3} \\
SpatialVLA~\cite{qu2025spatialvla} & 88.0 & \textbf{82.5} & 41.8 & - & \textbf{70.7} \\
$\pi_0$~\cite{black2024pi_0} & 75.2 & 63.7 & 25.6 & - & 54.8 \\
$\pi_0$-FAST~\cite{pertsch2025fast} & 77.6 & 68.2 & 31.3 & - & 59.0 \\
GR00T N1.5~\cite{bjorck2025gr00t} & 69.3 & 68.7 & 35.8 & 4.0 & 44.5 \\
Magma~\cite{yang2025magma} & 68.8 & 65.7 & \textbf{53.4} & 18.5 & 51.6 \\
\hline
QwenGR00T~\cite{community2026starvla} & \underline{92.5} & 59.2 & \underline{50.2} & \underline{\underline{33.9}} & 59.0\\
\rowcolor{aliceblue!60} ActAlign (Ours) & \textbf{93.2} & 65.2 & \underline{\underline{42.4}} & \underline{36.8}& \underline{\underline{59.4}}\\
        \bottomrule[1.25pt]
    \end{tabular}
    \caption{Simulation results on the SimplerEnv Google Robot benchmark, including Pick Coke Can (PC), Move Near (MN), Open Drawer (OD), and Open Top Drawer (OTD). The \textbf{best},
\underline{second-best}, and \underline{\underline{third-best}} results are highlighted. Our method achieves competitive performance compared with baselines requiring extra pre-training data. The OD drop is largely due to partial drawer openings short of the required 15\,cm.}
    \label{table-simpler-agg}
\end{table}

\begin{table}[h]
    \small
    \setlength{\tabcolsep}{4pt}
    \centering
    \begin{tabular}{l|cccc|c}
        \toprule[1.25pt]
        {Methods}  & Spatial & Object & Goal & Long & Avg

\\ \hline
Diffusion Policy~\cite{chi2025diffusion} & 78.3 & 92.5 & 68.3 & 50.5 & 72.4 \\
TraceVLA~\cite{zheng2024tracevla}  & 84.6 & 85.2 & 75.1 & 54.1 & 74.8 \\
Octo~\cite{team2024octo} & 78.9 & 85.7 & 84.6 & 51.1 & 75.1 \\
OpenVLA~\cite{kim2024openvla} & 84.7 & 88.4 & 79.2 & 53.7 & 76.5 \\
SpatialVLA~\cite{qu2025spatialvla} & 88.2 & 89.9 & 78.6 & 55.5 & 78.1 \\
GRAPE~\cite{zhang2024grape} & 87.6 & 91.2 & 82.2 & 55.8 & 79.2 \\
VLA-RL~\cite{lu2025vla} & 90.2 & 91.8 & 82.2 & 59.8 & 81.0 \\
CoT-VLA~\cite{zhao2025cot} & 87.5 & 91.6 & 87.6 & 69.0 & 83.9 \\
WorldVLA~\cite{cen2025worldvla} & 87.6 & 96.2 & 83.4 & 60.0 & 81.8 \\
ThinkAct~\cite{huang2026thinkact} & 88.3 & 91.4 & 87.1 & 70.9 & 84.4 \\
$\pi_0$-FAST~\cite{pertsch2025fast} & 96.4 & 96.8 & 88.6 & 60.2 & 85.5 \\
VLA-OS~\cite{gao2026vla} & 87.0 & 96.5 & 92.7 & 66.0 & 85.6 \\
MolmoAct~\cite{lee2025molmoact} & 87.0 & 95.4 & 87.6 & 77.2 & 86.6 \\
NORA~\cite{hung2025nora} & 92.2 & 95.4 & 89.4 & 74.6 & 87.9 \\
FlowVLA~\cite{zhong2025flowvla} & 93.2 & 95.0 & 91.6 & 72.6 & 88.1 \\
4D-VLA~\cite{zhang20264d} & 88.9 & 95.2 & 90.9 & 79.1 & 88.6 \\
SmolVLA~\cite{shukor2025smolvla} & 93.0 & 94.0 & 91.0 & 77.0 & 88.8 \\
GraspVLA~\cite{deng2025graspvla} & -- & 94.1 & 91.2 & 82.0 & 89.1 \\
GR00T N1~\cite{bjorck2025gr00t} & 94.4 & 97.6 & 93.0 & 90.6 & 93.9 \\
$\pi_0$~\cite{black2024pi_0} & \underline{\underline{96.8}} & 98.8 & 95.8 & 85.2 & 94.2 \\
PD-VLA~\cite{song2025pd} & 95.5 & 96.7 & 94.9 & 91.7 & 94.7 \\
UniVLA~\cite{bu2025univla} & 96.5 & 96.8 & 95.6 & 92.0 & 95.2 \\
UnifiedVLA~\cite{wang2025unified} & 95.4 & 98.8 & 93.6 & 94.0 & 95.5 \\
OpenVLA-OFT~\cite{kim2025fine}  & \underline{97.6} & 98.4 & \underline{97.9} & \underline{\underline{94.5}} & \underline{97.1} \\
VLA-Adapter~\cite{wang2026vla} & \textbf{97.8} & \underline{99.2} & 97.2 & \underline{95.0} & \textbf{97.3} \\

\hline
QwenGR00T~\cite{community2026starvla} & 95.0 & \underline{\underline{99.0}} & \underline{\underline{97.6}} & 93.8 & 96.4\\
\rowcolor{aliceblue!60} ActAlign (Ours) & 94.4 & \textbf{99.4} & \textbf{98.0} & \textbf{95.2}& \underline{\underline{96.8}}\\
        \bottomrule[1.25pt]
    \end{tabular}
    \caption{Simulation results on LIBERO (in-domain performance). The \textbf{best},
\underline{second-best}, and \underline{\underline{third-best}} results are highlighted. Our method achieves the best performance on Object, Goal, and Long.}
    \label{table-libero}
\end{table}

\paragraph{Results on SimplerEnv.} We train ActAlign on the Bridge-v2 and Fractal datasets and evaluate it on SimplerEnv. The variant-aggregated results are reported in Table~\ref{table-simpler-agg}. Compared with pretrained baselines, ActAlign achieves comparable overall performance and obtains the best result on the Pick Coke Can task, demonstrating its effectiveness in learning action-aware representations across different settings. The drop on Open Drawer mainly comes from a mismatch with the success criterion rather than from failing to perform the task: ActAlign more often opens the drawer by less than the 15\,cm that SimplerEnv requires. As the required opening distance is relaxed, ActAlign becomes comparable to QwenGR00T (see Appendix). This also explains why ActAlign is not penalized on Open Top Drawer and Place Apple (OTD), where an opening of 5\,cm is sufficient, and instead outperforms QwenGR00T.

\paragraph{Results on RoboTwin.} We use VLAct~\cite{yang2026beyond} as the VLM backbone and train ActAlign with 50 clean and 500 randomized trajectories per task, then evaluate it on RoboTwin 2.0. As shown in Table~\ref{table-robotwin}, ActAlign achieves the best performance. In particular, compared with the VLAct-GR00T baseline built on the same VLM backbone, ActAlign improves the success rate in the Random generalization setting by 4.2 points. These results highlight the benefit of learning action-aware representations and show that ActAlign is not tied to a specific backbone: even for a VLM that has already been pretrained on robot data, it further enhances action-aware representation learning.

\begin{table}[h]
    \centering
    \begin{tabular}{l|cc|c}
        \toprule[1.25pt]
        {Methods} & Clean & Random & Avg

\\ \hline

$\pi_0$~\cite{black2024pi_0}       & 65.9 & 58.4 & 62.2 \\
$\pi_{0.5}$~\cite{intelligence2025pi_}    & 82.7 & 76.8 & 79.8 \\
X-VLA~\cite{zheng2026x}          & 72.8 & 72.8 & 72.8 \\
Lingbot-VLA~\cite{wu2026pragmatic}   & 88.6 & 86.7 & 87.7 \\
Abot-M0~\cite{yang2026abot}       & 86.1 & 85.1 & 85.6 \\
InternVLA-A1~\cite{cai2026internvla}   & 89.4 & \underline{89.6} & \underline{\underline{89.5}} \\
Being-H0.7~\cite{luo2026being}     & \underline{90.2} & \underline{89.6} & \underline{89.9} \\
\hline
\rowcolor{mygray}\multicolumn{4}{l}{ \emph{Trained on VLAct Backbone}} \\
VLAct-GR00T~\cite{yang2026beyond}& \underline{\underline{89.6}} & \underline{\underline{87.4}} & 88.5\\
\rowcolor{aliceblue!60} ActAlign (Ours) & \textbf{90.7} & \textbf{91.6} & \textbf{91.2}\\
        \bottomrule[1.25pt]
    \end{tabular}
    \caption{Simulation results on the RoboTwin 2.0 benchmark, including Clean and Random settings. The \textbf{best},
\underline{second-best}, and \underline{\underline{third-best}} results are highlighted. With VLAct as the VLM backbone, our method achieves the best performance.}
    \label{table-robotwin}
\end{table}

\begin{table}[h]
    \small
    \setlength{\tabcolsep}{4pt}
    \centering
    \begin{tabular}{l|c|c|ccc}
        \toprule[1.25pt]
        \multirow{2}{*}{Methods} & \multirow{2}{*}{\makecell[c]{Pre- \\Train}}  & \multirow{2}{*}{\makecell[c]{In- \\Domain}} & \multicolumn{3}{c}{OOD Generalization} \\
        & & & Object & Robot & Camera \\

\hline
 $\pi_{0.5}$~\cite{intelligence2025pi_} & \ding{51} & 30/30 & 7/10 & \textbf{6/10} & 8/10 \\
 QwenGR00T~\cite{community2026starvla} & \ding{55} & 26/30 & 7/10 & 3/10 & 5/10 \\
 ActAlign (Ours) & \ding{55} & 29/30 & \textbf{8/10} &  \textbf{6/10} & \textbf{9/10}\\

        \bottomrule[1.25pt]
    \end{tabular}
    \caption{Real robot results. Each method is fairly assessed over 10 trials on each task.}
    \label{table-real}
\end{table}

\begin{figure}[t]
\centering
\includegraphics[width=0.98\columnwidth]{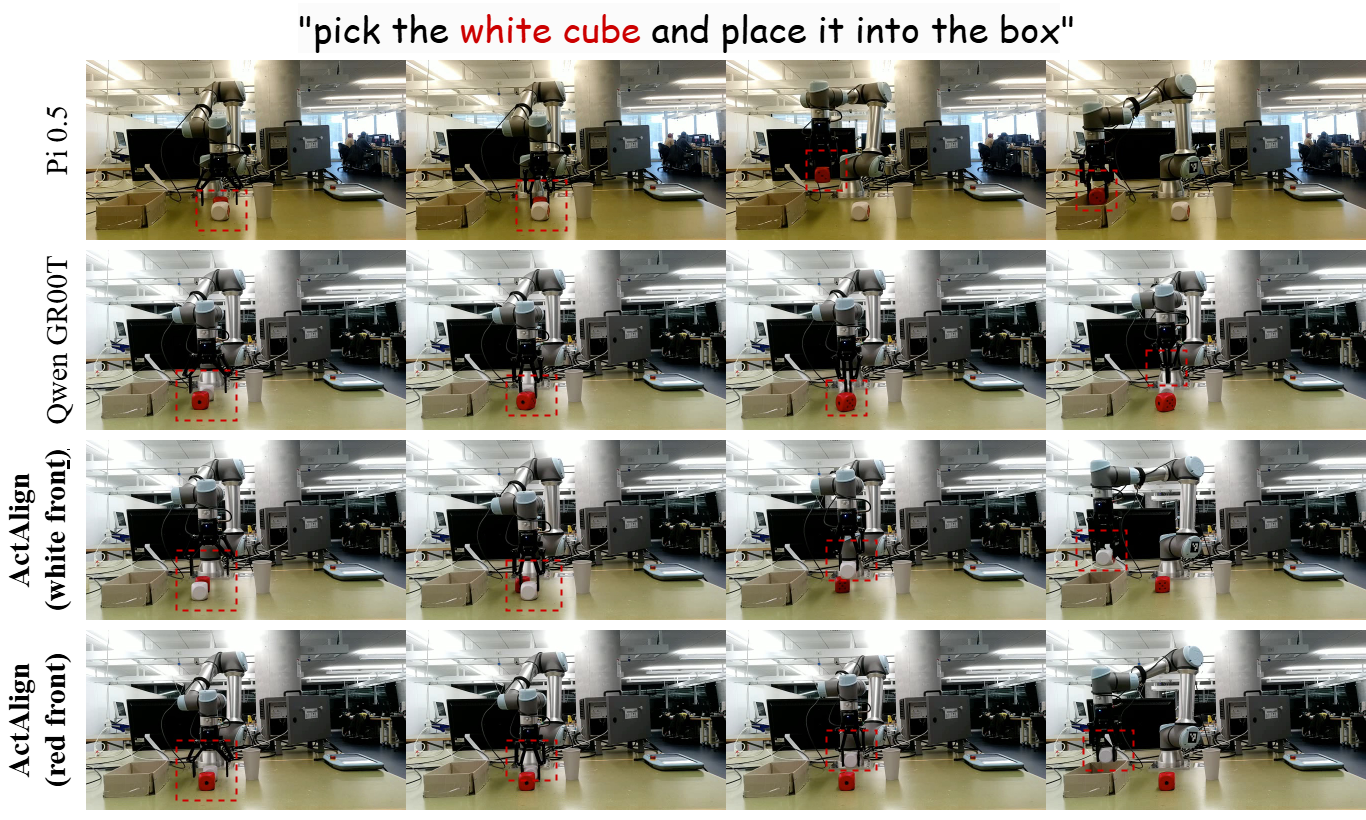}
\caption{Real robot results on object generalization. ActAlign distinguishes the new white cube from the training red cube, and successfully completes the task.}
\label{fig1-real}
\end{figure}

\paragraph{Results on Real Robot.} We use a 6-DoF UR arm with a parallel gripper and design pick-and-place tasks with three training objects: a red cube, a cup, and a tape roll. For each object, we collect 20 demonstrations for training. During evaluation, we test both in-domain performance and OOD generalization, including novel-object generalization with a white cube, robot initial state generalization, and camera view generalization.
As shown in Table~\ref{table-real}, for in-domain evaluation, ActAlign achieves performance comparable to the large-scale pretrained $\pi_{0.5}$ model \cite{intelligence2025pi_}, while outperforming QwenGR00T, which uses the same backbone architecture. For OOD generalization, ActAlign achieves the best overall performance, slightly better than $\pi_{0.5}$. In particular, compared with QwenGR00T, ActAlign brings substantial improvements (from 3/10 to 6/10 and 5/10 to 9/10) under action-related shifts. We also provide qualitative examples in Fig.~\ref{fig1-real}, further demonstrating ActAlign's robustness and generalization in different settings. More results are in the Appendix.

\subsection{Analysis}
\paragraph{Ablation.} As shown in Table~\ref{table-ab-framework}, we ablate the proposed action-aware alignment module, including the alignment loss and decoder sharing with the diffusion action head. Using both components achieves the best performance, demonstrating the effectiveness of jointly aligning VLM representations with action-relevant information and combining this alignment with action generation.
We further analyze the weighting coefficient $\lambda$ between the alignment loss and the action prediction loss, as shown in Table~\ref{table-ab-lamda}. The best performance is achieved with $\lambda=0.1$, suggesting that a moderate alignment weight provides useful action-aware alignment while preserving the action generation capability of the diffusion head.

\begin{table}[t]
    \centering
    \small
    \PaperTableStyle
    \setlength{\tabcolsep}{2pt}
    \begin{tabular*}{\linewidth}{@{\extracolsep{\fill}}>{\hspace{2pt}}cccc<{\hspace{2pt}}@{}}
        $\gL_{align}$ & \tablehead{Share\\Decoder} & \tablehead{In-Domain$^{\uparrow}$\\(LIBERO)} & \tablehead{Out-of-Domain$^{\uparrow}$\\(LIBERO-Plus)} \\
        \tabheadrule
        \ding{55} & \ding{55} & \scoreonly{96.4} & \scoreonly{74.1} \\
        \ding{51} & \ding{55} & \scoredelta{96.3}{-0.1} & \scoredelta{77.4}{+3.3} \\
        \shadedrow
        \ding{51} & \ding{51} & \scoredelta{\textbf{96.8}}{+0.4} & \scoredelta{\textbf{78.4}}{+4.3} \\
    \end{tabular*}
    \caption{\textbf{Ablation on design choices of ActAlign.} The first row is the QwenGR00T baseline and changes are relative to it. Both components help, and the gain comes mainly from OOD.}
    \label{table-ab-framework}
\end{table}

\begin{table}[t]
    \centering
    \small
    \PaperTableStyle
    \setlength{\tabcolsep}{2pt}
    \begin{tabular*}{\linewidth}{@{\extracolsep{\fill}}>{\hspace{2pt}}lcccc<{\hspace{2pt}}@{}}
        Loss weight $\lambda$ & 0 & 0.1 & 0.3 & 0.5 \\
        \tabheadrule[0.8pt]
        Out-of-Domain$^{\uparrow}$ (LIBERO-Plus) & 74.1 & \textbf{78.37} & 75.02 & 76.93 \\
    \end{tabular*}
    \caption{\textbf{Ablation on the loss weight $\lambda$.} Average out-of-domain success rate on LIBERO-Plus. We use $\lambda=0.1$ by default.}
    \label{table-ab-lamda}
\end{table}

\begin{figure}[t]
\centering
\includegraphics[width=0.98\columnwidth]{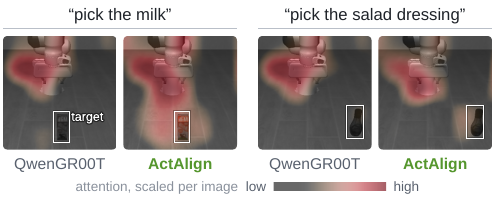}
\caption{Cross-attention visualization between the VLM and action prediction head. QwenGR00T concentrates on the robot arm, while ActAlign spreads attention over the workspace (e.g., movable areas and the target).}
\label{fig1-attn}
\end{figure}

\paragraph {Quantitative and Visualization Analysis.}
We first quantify the action-aware information in the learned representations with the cross-object linear probe. As shown in Fig.~\ref{fig1-gtype}(b), ActAlign reaches 91.4\%, compared with 85.7\% for QwenGR00T, indicating that explicit alignment encodes more action-aware information than VLA fine-tuning alone.
For visualization, we compare t-SNE visualizations by clustering representations according to object categories and action patterns. As shown in Fig.~\ref{fig1-gtype}(c), ActAlign learns more discriminative action-aware representations, indicating improved action-aware structure.
We further visualize cross-attention maps between the VLM and action prediction head in Fig.~\ref{fig1-attn}. The baseline QwenGR00T mainly attends to the robot arm, while ActAlign distributes attention more broadly over the workspace (e.g., movable areas and the target). This aligns with the probing results and further shows that ActAlign learns action-aware representations for robust action prediction.

\section{Discussion}
ActAlign relates to two lines of work.
\textbf{Reconstruction-based supervision.} Prior methods add auxiliary objectives in the visual domain, such as
reconstructing gaze regions~\cite{song2026reconvla}, predicting future or subgoal images~\cite{cen2025worldvla,zhao2025cot,zhong2025flowvla}, or aligning features with visual teachers~\cite{li2026spatial,kachaev2025don}. These objectives mainly strengthen visual and spatial understanding, requiring additional annotations and models. In contrast, ActAlign reconstructs the action trajectory itself from the VLM representations. The supervision therefore lies directly in the action space, is already available in every demonstration without extra annotation or external models, and targets the action-aware information that visual objectives do not explicitly address.
\textbf{Action prediction as auxiliary supervision.} Other methods also supervise with action, such as discretized action-token co-training~\cite{driess2026knowledge,zhang2026vlm4vla} or continued training with different action heads~\cite{yang2026beyond} in different output spaces. ActAlign instead decodes the projected VLM representations with the same decoder as the diffusion action prediction head, so that representation alignment and action generation are combined in a single action-aware latent space, allowing the action-aware information learned through alignment to directly benefit action generation.


\section{Conclusion}
\label{sec:con}
In this work, we identify the representation gap between VLM pretraining and VLA task requirements as an important factor limiting action-related generalization in current VLAs. While VLMs mainly learn object- and semantic-centric representations from visual-language tasks, VLAs require action-aware representations that capture robot states and manipulation dynamics beyond semantic understanding. To address this gap, we propose ActAlign, a method without additional annotations, using action embeddings to align VLM representations through a reconstruction objective and sharing the decoder with the diffusion action head for improved action generation. Our work offers a representation-learning perspective for analyzing VLAs and takes a step toward more action-aware and generalizable embodied models.

\label{sec:satement}
\section*{LLM Usage Statement}
We used LLMs as an assistive tool in preparing this paper.
\textbf{Writing:} Claude was used to edit author-written text for grammar and clarity throughout the paper.
\textbf{Figures:} Claude assisted in redesigning the layout and color scheme of figures, including generating editable diagram source files with all content checked by the authors.
\textbf{Code:} Claude was used to help write parts of the implementation and experiment code; all generated code was reviewed, tested, and verified by the authors.

{
    \small
    \bibliographystyle{ieeenat_fullname}
    \bibliography{main}
}

\label{sec:supplementary}
\clearpage
\maketitlesupplementary

\section*{Overview}
This supplementary material is organized as follows:
\begin{itemize}
    \item \hyperref[sec:supp-implementation]{\textbf{Section~\ref*{sec:supp-implementation}: Implementation Details}} describes the datasets, model architecture, training configurations, and time costs.
    \item \hyperref[sec:supp-additional]{\textbf{Section~\ref*{sec:supp-additional}: Additional Experiments}}
    \begin{itemize}
        \item \hyperref[sec:supp-drawer-threshold]{Open Drawer Threshold Analysis}
        \item \hyperref[sec:supp-object-probe]{Object Linear Probing}
        \item \hyperref[sec:supp-ur]{Qualitative Results on the UR Robot}
        \item \hyperref[sec:supp-dobot]{Experiments on the Dobot Robot}
        \item \hyperref[sec:supp-vlact-libero]{VLAct Backbone on LIBERO-Plus}
        \item \hyperref[sec:supp-simplerenv]{Simulation Results on SimplerEnv}
    \end{itemize}
\end{itemize}

\section{Implementation Details}
\label{sec:supp-implementation}

\subsection{Datasets}
We evaluate ActAlign on simulated manipulation benchmarks and two real-robot platforms, as described below.
\begin{itemize}
\item \textbf{LIBERO.} LIBERO~\cite{liu2023libero} comprises four task suites covering spatial relations, object manipulation, goal specifications, and long-horizon tasks. We evaluate in-domain performance using 50 episodes per task.
\item \textbf{LIBERO-Plus.} LIBERO-Plus~\cite{fei2025libero} introduces out-of-domain (OOD) variations in objects, backgrounds, noise, lighting, layouts, robot initial states, and camera viewpoints. We evaluate the policy trained on LIBERO on these variants to assess generalization under shifts.
\item \textbf{SimplerEnv.} SimplerEnv~\cite{li2024evaluating} provides realistic simulation environments for evaluating manipulation policies across robot embodiments, scenes, and task variants. We evaluate on the Google Robot and WidowX/Bridge benchmarks. For our experiments, we repeat both policy training and evaluation and report mean success rates.
\item \textbf{RoboTwin 2.0.} RoboTwin 2.0~\cite{chen2025robotwin} is a bimanual manipulation benchmark with Clean and Random evaluation settings. We train with 50 clean and 500 randomized trajectories per task and report success rates in both settings to assess performance and generalization.

\item \textbf{UR robot.} We collect pick-and-place demonstrations using a UR robot with front and wrist cameras. The dataset contains 20 demonstrations for each of three objects---a red cube, a cup, and a tape roll---with varied object layouts. We evaluate in-domain performance and generalization to novel objects, robot initial states, and camera viewpoints.
\item \textbf{Dobot robot.} We collect 60 block-pushing demonstrations on a four-axis Dobot Magician: 30 leftward and 30 rightward pushes. The top-view and side-view cameras and the robot initial state are fixed during collection, while block placement and pushing direction vary. Section~\ref{sec:supp-dobot} reports performance under the standard setup and changes in robot initial state and camera viewpoint.

\end{itemize}

\subsection{Training Details}\paragraph{Model and initialization.}
For the main LIBERO, SimplerEnv, and real robot experiments, ActAlign uses a Qwen3-VL-4B-Instruct backbone, a diffusion transformer (DiT) action prediction head, a linear alignment projector, and a two-layer MLP action decoder. For RoboTwin 2.0 and the additional LIBERO-Plus experiments (Section~\ref{sec:supp-vlact-libero}), we instead initialize the VLM backbone from VLAct~\cite{yang2026beyond}, which has undergone continued pretraining on robot data. We initialize the VLM from the pretrained weights and train the policy on the corresponding robot dataset without an additional large-scale robot pretraining stage. All learnable components are optimized jointly using the action prediction and representation alignment objectives, with an alignment loss weight of $\lambda=0.1$.

\paragraph{Benchmark-specific training.}
For the main LIBERO experiments, we jointly train on the four LIBERO task suites for 30K steps with a per-GPU batch size of 8, then evaluate the resulting policy on LIBERO and LIBERO-Plus. For SimplerEnv, we train on Bridge-v2 and Fractal for 50K steps with a per-GPU batch size of 16. For RoboTwin 2.0, we train on 50 clean and 500 randomized trajectories per task for 150K steps with a per-GPU batch size of 16. For the real robot experiments, we train on 60 demonstrations for 5K steps with a per-GPU batch size of 16. All settings use a learning rate of $1e^{-5}$. Table~\ref{table-hyper} summarizes the shared architecture and learning rates.

\begin{table}[h]
    \setlength{\tabcolsep}{4pt}
    \centering
    \begin{tabular}{l|c}
        \toprule[1.25pt]
        VLM backbone & Qwen3-VL-4B-Instruct/VLAct \\
        Action prediction head & DiT\\
        Alignment projector & Linear \\
        Action decoder &2-layer MLP \\
        Alignment loss weight $\lambda$ & 0.1\\
        Learning rate & $1e^{-5}$ \\
        \bottomrule[1.25pt]
    \end{tabular}
    \caption{Architecture and shared learning rate for simulation and real robot experiments.}
    \label{table-hyper}
\end{table}

\begin{table*}[t]
    \centering
    \small
    \setlength{\tabcolsep}{8pt}
    \begin{tabular}{lccccc}
        \toprule
        Benchmark & GPUs & Batch / GPU & Global batch & Training steps & Time / run (h) \\
        \midrule
        LIBERO & 8 & 8 & 64 & 30K & $\approx 6.8$ \\
        SimplerEnv & 4 & 16 & 64 & 50K & $\approx 24$ \\
        RoboTwin 2.0 & 8 & 16 & 128 & 150K & $\approx 50$ \\
        Real robot & 4 & 16 & 64 & 5K & $\approx 2$ \\
        \bottomrule
    \end{tabular}
    \caption{Training configurations and computational cost of ActAlign on NVIDIA H100 (94\,GB) GPUs with DeepSpeed ZeRO-2. Global batch size is the total batch size across all GPUs. Training time is the approximate wall-clock time per run. The LIBERO-trained policy is evaluated on both LIBERO and LIBERO-Plus.}
    \label{tab:supp-training-compute}
\end{table*}

\paragraph{Hardware and training cost.}
The configurations in Table~\ref{tab:supp-training-compute} use NVIDIA H100 GPUs with 94\,GB of memory per GPU and DeepSpeed ZeRO-2. Batch sizes in the text are reported per GPU unless stated otherwise. The table lists the number of GPUs, per-GPU and global batch sizes, training steps, and approximate wall-clock time per run.

\section{Additional Experiments}
\label{sec:supp-additional}

\subsection{Open Drawer Threshold Analysis}
\label{sec:supp-drawer-threshold}
We analyze the performance gap between ActAlign and QwenGR00T on the Open Drawer task in the SimplerEnv Google Robot benchmark (Table~\ref{table-simpler-agg}). Specifically, we vary the minimum drawer-opening distance required for a trial to count as successful. Under the official criterion, the drawer must open by at least 0.15\,m; smaller openings are counted as failures. We report variant-aggregated success rates at thresholds of 0.15, 0.12, 0.10, 0.08, and 0.05\,m, using mean success rates for ActAlign.

\begin{figure}[h]
    \centering
    \includegraphics[width=0.98\columnwidth]{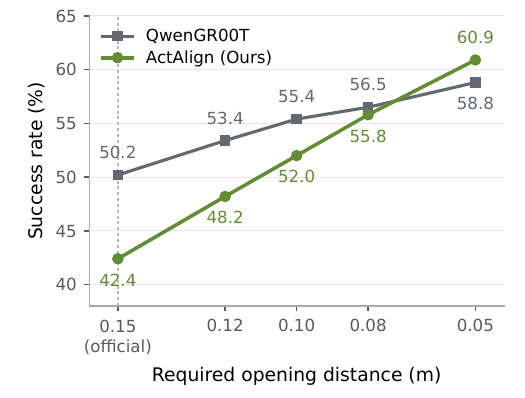}
    \caption{Analysis of the success criterion on SimplerEnv Open Drawer. Thresholds decrease from left to right, starting at the official value of 0.15\,m. Curves show variant-aggregated success rates, with mean results for ActAlign. As the threshold decreases, ActAlign approaches QwenGR00T and exceeds it at 0.05\,m.}
    \label{fig:supp-drawer-threshold}
\end{figure}

As shown in Fig.~\ref{fig:supp-drawer-threshold}, the performance gap between ActAlign and QwenGR00T narrows as the minimum opening distance is reduced. At the official threshold of 0.15\,m, ActAlign achieves a success rate of 42.4\%, compared with 50.2\% for QwenGR00T. The two methods perform similarly at 0.08\,m, while at 0.05\,m, ActAlign reaches 60.9\%, surpassing QwenGR00T by 2.1 percentage points.
This trend supports the explanation that openings shorter than the required distance account for a substantial part of ActAlign's lower score under the official criterion, rather than a failure to open the drawer. All main-paper comparisons retain the official 0.15\,m criterion.

\subsection{Object Linear Probing}
\label{sec:supp-object-probe}
We use an object linear probe to examine whether action-aware alignment affects object recognition, complementing the cross-object action-pattern probe in the main paper.
We conduct an 80-class object-category linear probe on crops from COCO~\cite{lin2014microsoft}. Following the action-probing setup, we freeze each backbone (Qwen3-VL, QwenGR00T, and ActAlign), provide only image and text inputs, and pool the final-layer text-token representations using the same pooling procedure. We then train a separate linear classifier on the extracted features for each model.

\begin{figure}[h]
    \centering
    \includegraphics[width=0.98\columnwidth]{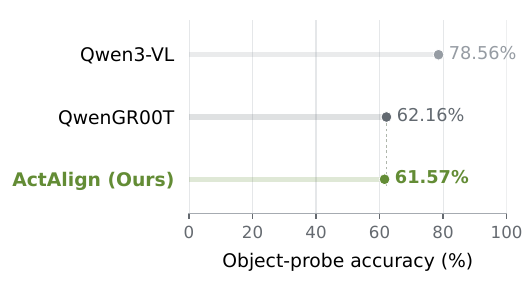}
    \caption{Object linear probing on COCO crops. Each frozen backbone is evaluated with a separate linear head trained on its final-layer text-pooled features. ActAlign achieves accuracy close to QwenGR00T (61.57\% versus 62.16\%).}
    \label{fig:supp-object-probe}
\end{figure}

\begin{table*}[t]
    \small
    \setlength{\tabcolsep}{4pt}
    \centering
    \begin{tabular}{l|ccccccc|c}
        \toprule[1.25pt]
        {Methods} & Camera & Robot & Language & Light & Background & Noise & Layout & Total

\\ \hline
\rowcolor{mygray}\multicolumn{9}{l}{ \emph{Trained on LIBERO-Plus (In-domain Adaptation)}} \\
OpenVLA-OFT~\cite{kim2025fine}  & 92.8 & 30.3 & 85.8 & 94.9 & 93.9 & 89.3 & 77.6 & 79.6 \\
\hline
 \rowcolor{mygray}\multicolumn{9}{l}{ \emph{Trained on LIBERO (Generalization)}} \\
OpenVLA~\cite{kim2024openvla} & 0.8 & 3.5 & 23.0 & 8.1 & 34.8 & 15.2 & 28.5 & 15.6 \\
OpenVLA-OFT~\cite{kim2025fine} & 56.4 & 31.9 & 79.5 & 88.7 & 93.3 & 75.8 & 74.2 & 69.6 \\
OpenVLA-OFT\_w~\cite{kim2025fine} & 10.4 & 38.7 & 70.5 & 76.8 & \underline{\underline{93.6}} & 49.9 & 69.9 & 55.8 \\
NORA~\cite{hung2025nora}  & 2.2 & 37.0 & 65.1 & 45.7 & 58.6 & 12.8 & 62.1 & 39.0 \\
WorldVLA~\cite{cen2025worldvla} & 0.1 & 27.9 & 41.6 & 43.7 & 17.1 & 10.9 & 38.0 & 25.0 \\
UniVLA~\cite{bu2025univla}  & 1.8 & 46.2 & 69.6 & 69.0 & 81.0 & 21.2 & 31.9 & 42.9 \\
$\pi_0$~\cite{black2024pi_0}  & 13.8 & 6.0 & 58.8 & 85.0 & 81.4 & \underline{\underline{79.0}} & 68.9 & 53.6 \\
$\pi_0$-Fast~\cite{pertsch2025fast}  & \textbf{65.1} & 21.6 & 61.0 & 73.2 & 73.2 & 74.4 & 68.8 & 61.6 \\
RIPT-VLA~\cite{tan2025interactive}  & 55.2 & 31.2 & 77.6 & 88.4 & 91.6 & 73.5 & 74.2 & 68.4 \\
OpenVLA-OFT\_m~\cite{kim2025fine} & 55.6 & 21.7 & 81.0 & 92.7 & 91.0 & 78.6 & 68.7 & 67.9 \\
\hline
QwenGR00T~\cite{community2026starvla}  & 53.1 & 55.5 & \underline{90.6} & 93.1 & \textbf{94.6} & 68.2 & 75.5 & 74.1\\
\rowcolor{aliceblue!60} ActAlign (Ours) &\underline{\underline{59.0}}  &\underline{\underline{60.2}}  &\textbf{91.2}  &\underline{\underline{96.2}} &93.3 &\underline{79.1} &\underline{\underline{79.7}} &\underline{\underline{78.4}} \\
\hline
\rowcolor{mygray}\multicolumn{9}{l}{\emph{VLAct backbone (trained on LIBERO)}} \\
VLAct-GR00T$^{\dagger}$ & \underline{60.0} & \underline{63.9} & 86.1 & \underline{97.0} & \textbf{94.6} & 77.1 & \underline{82.3} & \underline{78.6} \\
\rowcolor{aliceblue!60} ActAlign (VLAct) & 57.2 & \textbf{66.9} & \underline{\underline{87.1}} & \textbf{98.0} & \underline{94.4} & \textbf{86.1} & \textbf{83.8} & \textbf{80.6} \\
        \bottomrule[1.25pt]
    \end{tabular}
    \caption{LIBERO-Plus success rates (\%). We reproduce the main-paper comparison and add results using the VLAct backbone~\cite{yang2026beyond}. Both VLAct-based policies are trained on LIBERO and evaluated on LIBERO-Plus. $\dagger$ marks VLAct-GR00T trained by us, rather than a result reported in the VLAct paper. The \textbf{best}, \underline{second-best}, and \underline{\underline{third-best}} scores among policies trained on LIBERO are highlighted.}
    \label{tab:supp-vlact-libero}
\end{table*}

As shown in Fig.~\ref{fig:supp-object-probe}, ActAlign achieves object-category accuracy comparable to QwenGR00T, differing by only 0.59 percentage points (61.57\% versus 62.16\%). Meanwhile, in the action-pattern probe reported in the main paper (Fig.~\ref{fig1-gtype}(b)), ActAlign improves accuracy from 85.7\% to 91.4\%. Together, these results suggest that action-aware alignment enhances action-relevant representations with little additional loss of object-category information relative to QwenGR00T. Both VLA models perform below the original Qwen3-VL on the object probe, which may reflect a loss of general object-category information during fine-tuning on robot data.

\subsection{VLAct Backbone on LIBERO-Plus}
\label{sec:supp-vlact-libero}
We further evaluate ActAlign with VLAct as the VLM backbone to examine whether action-aware alignment remains beneficial after robot-data continued pre-training. We train both VLAct-GR00T and ActAlign on standard LIBERO and evaluate them on LIBERO-Plus. VLAct-GR00T, marked with $\dagger$ in Table~\ref{tab:supp-vlact-libero}, is a baseline trained by us, as the VLAct paper does not report LIBERO-Plus results with a GR00T action head.

We extend Table~\ref{table-libero-plus} in the main paper with two VLAct-based policies. As shown in Table~\ref{tab:supp-vlact-libero}, ActAlign improves the overall success rate from 78.6\% to 80.6\%, with gains in most evaluation settings. These results suggest that action-aware alignment remains beneficial even when the VLM backbone has undergone continued pretraining on robot data. Moreover, ActAlign initialized directly from Qwen3-VL achieves performance comparable to VLAct-GR00T (78.4\% versus 78.6\%), suggesting that our alignment objective helps learn effective action-aware representations without an additional robot-data pretraining stage.

\begin{table}[h]
    \centering
    \begin{tabular}{l|cccc|c}
        \toprule[1.25pt]
        {Methods}  & ST & CP & SB & EB & Avg

\\ \hline
RT-1-X~\cite{o2024open}        & 0.0  & 4.2  & 0.0  & 0.0   & 1.1  \\
Octo-Base~\cite{team2024octo}    & 15.8 & 12.5 & 0.0  & 41.7  & 17.5 \\
Octo-Small~\cite{team2024octo}   & 41.7 & 8.2  & 0.0  & 56.7  & 26.7 \\
OpenVLA~\cite{kim2024openvla}      & 4.2  & 0.0  & 0.0  & 12.5  & 4.2  \\
CogACT~\cite{li2024cogact}       & 71.7 & 50.8 & 15.0 & 67.5  & 51.3 \\
SpatialVLA~\cite{qu2025spatialvla}   & 16.7 & 25.0 & 29.2 & \textbf{100.0} & 42.7 \\
$\pi_0$~\cite{black2024pi_0}      & 29.1 & 0.0  & 16.6 & 62.5  & 27.1 \\
$\pi_0$-FAST~\cite{pertsch2025fast} & 29.1 & 21.9 & 10.8 & 66.6  & 32.1 \\
GR00T N1.5~\cite{bjorck2025gr00t}   & \underline{75.3} & \underline{54.3} & \textbf{57.0} & 61.3  & \underline{\underline{61.9}} \\
Magma~\cite{yang2025magma}        & 37.5 & 31.0 & 12.7 & 60.5  & 35.8 \\

\hline
QwenGR00T~\cite{community2026starvla} & \textbf{80.0} & \underline{\underline{53.3}} & \underline{\underline{35.8}} & \underline{82.5} & \underline{62.9}\\
\rowcolor{aliceblue!60} ActAlign (Ours) & \underline{\underline{74.2}} & \textbf{64.2} & \underline{38.3} & \underline{\underline{76.7}}& \textbf{63.4}\\
        \bottomrule[1.25pt]
    \end{tabular}
    \caption{Success rates (\%) on the SimplerEnv WidowX/Bridge benchmark: Put Spoon on Towel (ST), Put Carrot on Plate (CP), Stack Green Block on Yellow Block (SB), and Put Eggplant in Yellow Basket (EB). The \textbf{best},
\underline{second-best}, and \underline{\underline{third-best}} results are highlighted.}
    \label{table-simpler-windowsx}

\end{table}
\subsection{Simulation Results on SimplerEnv}
\label{sec:supp-simplerenv}
We report additional results on the SimplerEnv WidowX/Bridge benchmark, which contains four tasks: Put Spoon on Towel, Put Carrot on Plate, Stack Green Block on Yellow Block, and Put Eggplant in Yellow Basket. As shown in Table~\ref{table-simpler-windowsx}, ActAlign achieves the highest reported average success rate among the compared methods (63.4\%), compared with 62.9\% for QwenGR00T.

\begin{figure}[t]
\centering
\includegraphics[width=0.98\columnwidth]{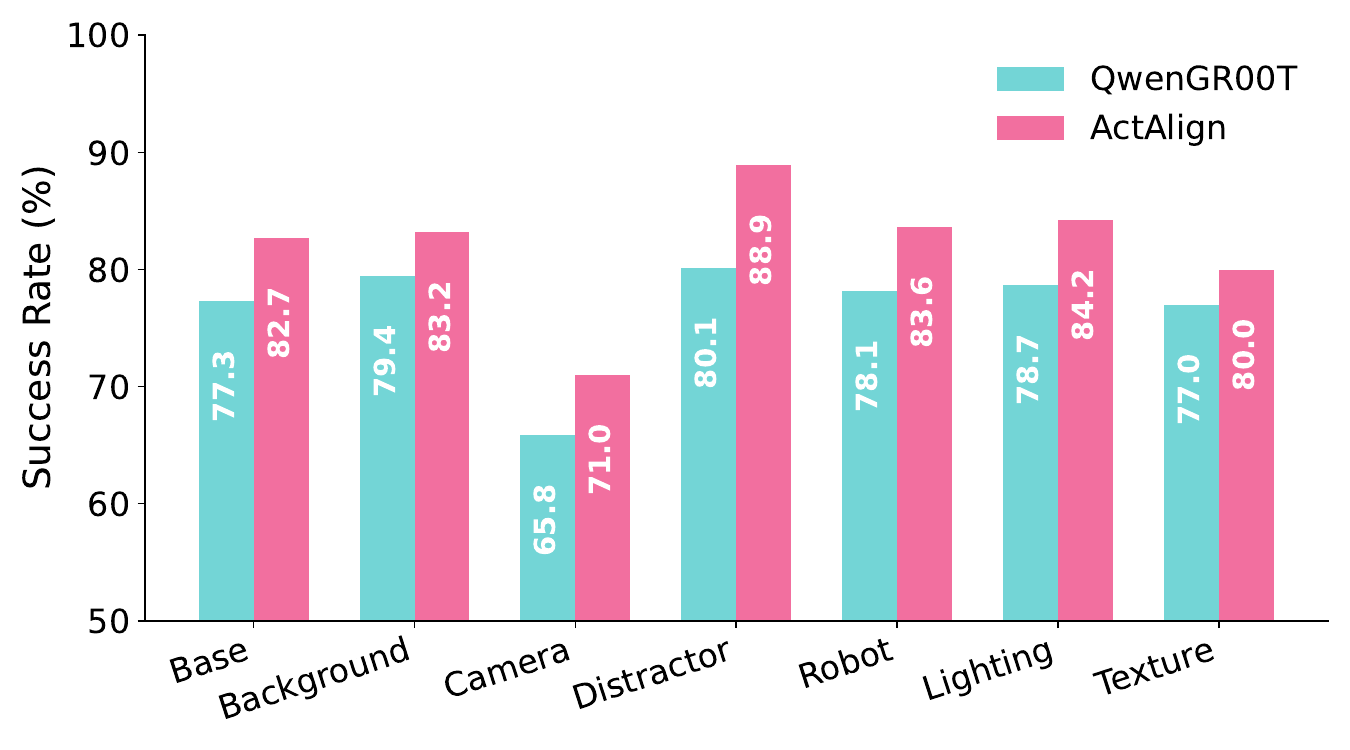}
\caption{Mean success rates on Pick Coke Can and Move Near across the base setting and environmental variants in SimplerEnv Google Robot.}
\label{fig1-simper}
\end{figure}

To examine performance across environmental shifts in more detail, we focus on the Pick Coke Can and Move Near tasks reported in Table~\ref{table-simpler-agg}, as these two tasks cover a broader range of shift types. Figure~\ref{fig1-simper} reports the mean success rate across these two tasks for the base setting and each variant. ActAlign outperforms QwenGR00T in all displayed settings, suggesting improved robustness and generalization to different distribution shifts and environmental changes.

\subsection{Experiments on the Dobot Robot}
\label{sec:supp-dobot}
We also evaluate block pushing on a four-axis Dobot Magician equipped with a pneumatic gripper. The policy receives images from top-view and side-view cameras. We collect 60 demonstrations, with 30 pushes in each direction (left and right). Camera viewpoints and the robot's initial state remain fixed during collection, while block positions and pushing directions vary. Training follows a setup similar to the UR experiments.

\begin{table}[h]
    \centering
    \small
    \setlength{\tabcolsep}{4pt}
    \begin{tabular}{l|lcc}
        \toprule
        Domain & Evaluation setting & QwenGR00T & \makecell{ActAlign\\(Ours)} \\
        \midrule
        In-domain & Push & 6/10 & 6/10 \\
        \midrule
        \multirow{2}{*}{\makecell{OOD \\ Generalization}} & Robot initial-state & 2/10 & 4/10 \\
         & Camera-view & 0/10 & 3/10 \\
        \bottomrule
    \end{tabular}
    \caption{Block-pushing results on the Dobot Magician. Each entry is the number of successful trials out of 10 evaluations.}
    \label{tab:supp-dobot}
\end{table}

Table~\ref{tab:supp-dobot} reports results for the in-domain push setting and two generalization settings. Both methods succeed in 6 of 10 trials under the in-domain setup. Under robot initial-state changes, ActAlign succeeds in 4 trials and QwenGR00T in 2. Under camera-view changes, ActAlign succeeds in 3 trials and QwenGR00T in none. These observations extend the UR results to a different platform and task: ActAlign matches the baseline in the in-domain setting and performs better in the two generalization settings.

\begin{figure*}[t]
\centering
\includegraphics[width=\textwidth,height=0.82\textheight,keepaspectratio]{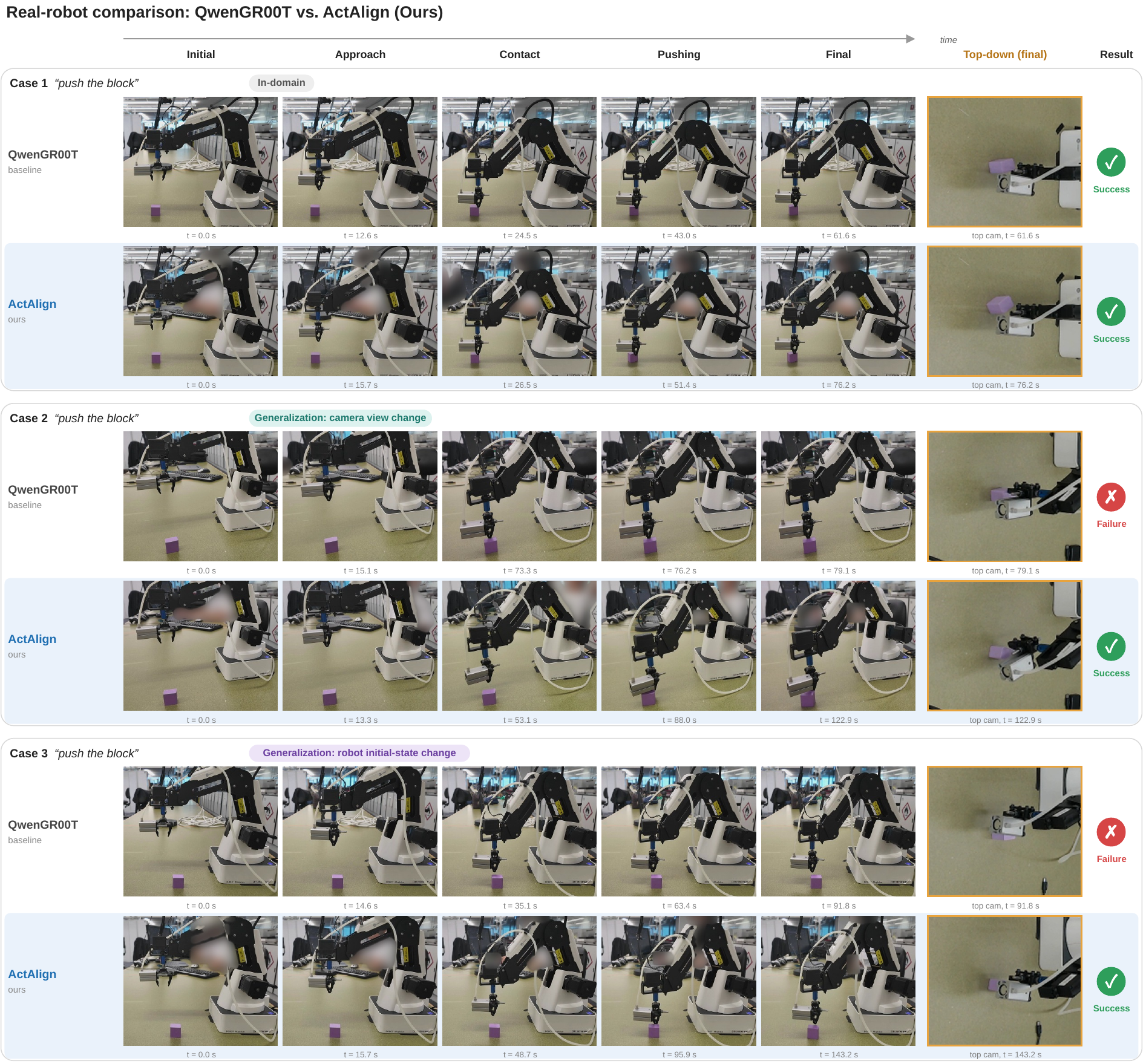}
\caption{Qualitative comparison on the Dobot block-pushing task. Both methods succeed in the in-domain example (Case 1), while only ActAlign succeeds in the illustrated camera-view (Case 2) and robot initial-state (Case 3) generalization examples. Side-view sequences show task execution, and top-down views show the final states.}
\label{fig:supp-dobot-qualitative}
\end{figure*}

Figure~\ref{fig:supp-dobot-qualitative} presents three representative block-pushing cases, with side-view action sequences and top-down views of the final states. In the in-domain example (Case 1), both QwenGR00T and ActAlign approach the block, establish contact, and successfully complete the push. Under a camera-view change (Case 2), QwenGR00T reaches the block but fails to complete the pushing motion, whereas ActAlign makes contact and successfully pushes the block. Under a robot initial-state change (Case 3), QwenGR00T again fails to complete the push, while ActAlign adjusts its approach from the changed starting configuration and moves the block successfully. These examples complement the quantitative results, illustrating comparable in-domain behavior and better adaptation by ActAlign in the two generalization settings.

\subsection{Qualitative Results on the UR Robot}
\label{sec:supp-ur}
We present qualitative examples from the UR pick-and-place experiments under changes in robot initial state and camera viewpoint.

\begin{figure*}[t]
\centering
\includegraphics[width=\textwidth]{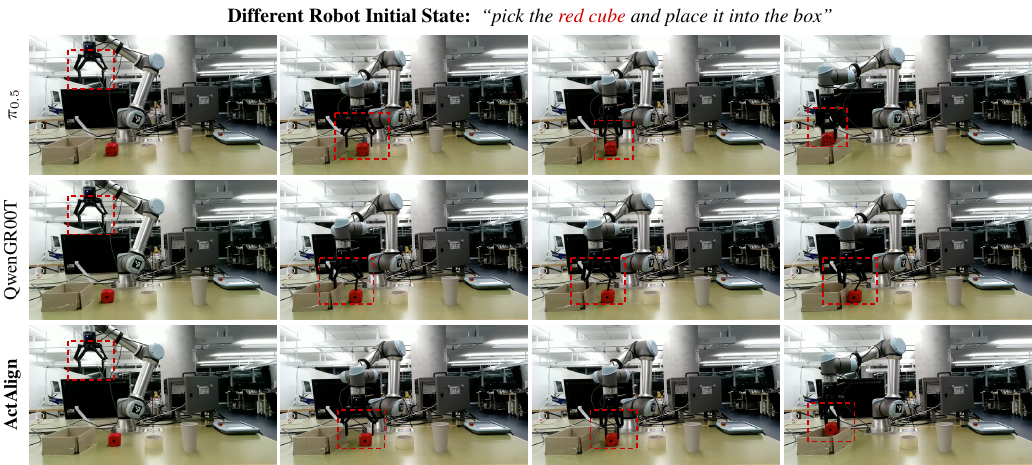}
\caption{A qualitative example of robot initial-state generalization on the UR robot. ActAlign adapts to the changed initial state and completes the pick-and-place task.}
\label{fig1-real-appen}
\end{figure*}

For robot initial-state generalization, we evaluate the task \emph{pick the red cube and place it into the box} from 10 different initial states. Figure~\ref{fig1-real-appen} shows one example: QwenGR00T fails to pick the object, whereas ActAlign and $\pi_{0.5}$ complete the task. Starting from a different robot initial state, ActAlign reaches the cube, grasps it, and transfers it into the box, while the cube remains on the table in the QwenGR00T rollout. This example illustrates ActAlign's ability to adjust its actions to a changed starting state and complete the full pick-and-place sequence.

\begin{figure*}[t]
\centering
\includegraphics[width=\textwidth]{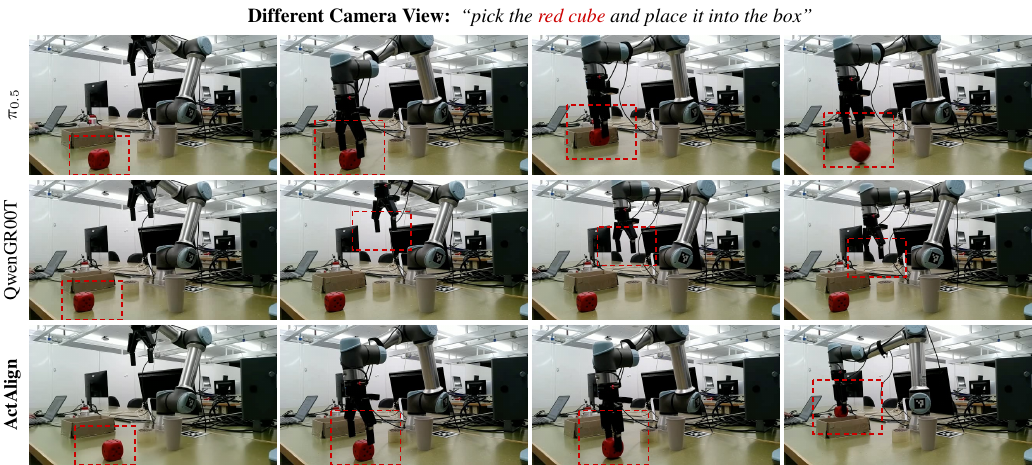}
\caption{A qualitative example of camera-view generalization on the UR robot. In the robot coordinate frame, the red cube is on the right and the box is on the left. ActAlign completes the task despite the changed camera viewpoint.}
\label{fig1-real-camera}
\end{figure*}

For camera-view generalization, we change the front-camera viewpoint and evaluate the same task at different object locations. In the example in Fig.~\ref{fig1-real-camera}, the red cube appears on the left in the image but lies on the robot's right in the robot coordinate frame. QwenGR00T moves left and fails to reach the cube. ActAlign and $\pi_{0.5}$ move toward the cube and pick it up. During placement, however, $\pi_{0.5}$ fails: the object appears to be above the box in the front view, although the box remains to the left of the object in the robot coordinate frame. ActAlign completes the placement. This example is consistent with better use of the front and wrist camera views to guide actions under viewpoint changes.

\end{document}